\documentclass[lettersize,journal]{IEEEtran}
\usepackage{amsmath,amsfonts}
\usepackage{algorithmic}
\usepackage{algorithm}
\usepackage{array}
\usepackage[caption=false,font=normalsize,labelfont=sf,textfont=sf]{subfig}
\usepackage{textcomp}
\usepackage{stfloats}
\usepackage{url}
\usepackage{verbatim}
\usepackage{graphicx}
\usepackage{cite}

\usepackage{xcolor}

\usepackage{amssymb}
\usepackage{caption} 
\usepackage{booktabs}
\usepackage{multirow}
\usepackage{hyperref}
\usepackage[utf8]{inputenc}

\usepackage{glossaries}

\makeglossaries
\newglossaryentry{3DMM}{
  name={3DMM},
  description={3D Morphable Model}
}

\begin{document}

\title{LoL-GPT: A Knowledge-Driven MLLM Framework for Teamfight Detection and Tactical Analysis in League of Legends}

\author{
    \IEEEauthorblockN{Grigor Grigoryan\IEEEauthorrefmark{1}, Cesar O. Diaz\IEEEauthorrefmark{2}, Jordi Sanchez-Riera\IEEEauthorrefmark{1}} \\
    \IEEEauthorblockA{\IEEEauthorrefmark{1}Institut de Robòtica i Informàtica Industrial (IRI), CSIC-UPC } \\
    \IEEEauthorblockA{\IEEEauthorrefmark{2}Omashu S.L }

}



\markboth{IEEE}%
{Shell \MakeLowercase{\textit{et al.}}: A Sample Article Using IEEEtran.cls for IEEE Journals}

\IEEEpubid{0000--0000/00\$00.00~\copyright~2021 IEEE}

\maketitle

\begin{abstract}
Teamfights are a central aspect of League of Legends (LoL), governing coordinated engagements between teams and often determining match outcomes. Although Multimodal Large Language Models (MLLMs) have achieved strong performance in general video understanding, they lack the domain-specific knowledge required to model the complex interactions underlying competitive gameplay, limiting their usefulness for tactical esports analysis.
We propose LoL-GPT, a framework that injects structured LoL knowledge into MLLMs to enhance their reasoning over gameplay dynamics. The approach is trained in incremental steps: first, the model learns to detect key in-game entities; second, it is aligned with semantic supervision to ground the notion of teamfights using curated textual annotations. Building on this domain adaptation, we perform downstream analysis of detected teamfights, including outcome prediction. Furthermore, we incorporate spatial positional information to identify meaningful formations and tactical patterns associated with successful engagements.
We evaluate each component through comprehensive quantitative and qualitative experiments. Results show that LoL-GPT consistently outperforms state-of-the-art MLLMs on teamfight understanding and outcome prediction, yielding more accurate and interpretable analyses. These findings demonstrate the effectiveness of domain-adapted multimodal models for fine-grained esports analytics.

\end{abstract}


\section{Introduction}
\label{sec:intro}

The rapid growth of competitive electronic sports (e-sports) has reshaped modern entertainment and professional gaming, with League of Legends (LoL) standing out as one of the most complex and widely played titles. As a real-time, multi-agent strategy game, LoL requires players to integrate high-level decision-making with precise mechanical execution across multiple phases, including laning, objective control, and coordinated team engagements. Each match features two teams of five players selecting champions with distinct abilities and roles, creating a highly dynamic environment characterized by rich combinatorial interactions and long-term temporal dependencies. Success in LoL emerges from the interplay of individual skill, team coordination, spatial positioning, and adaptive decision-making under uncertainty. The increasing availability of professional match recordings and live broadcasts has consequently opened new opportunities for automated gameplay analysis and tactical insight generation \cite{kim2025structured, chen2023internvl}.

\begin{figure}[t]
 \centering
 \includegraphics[width=\linewidth]{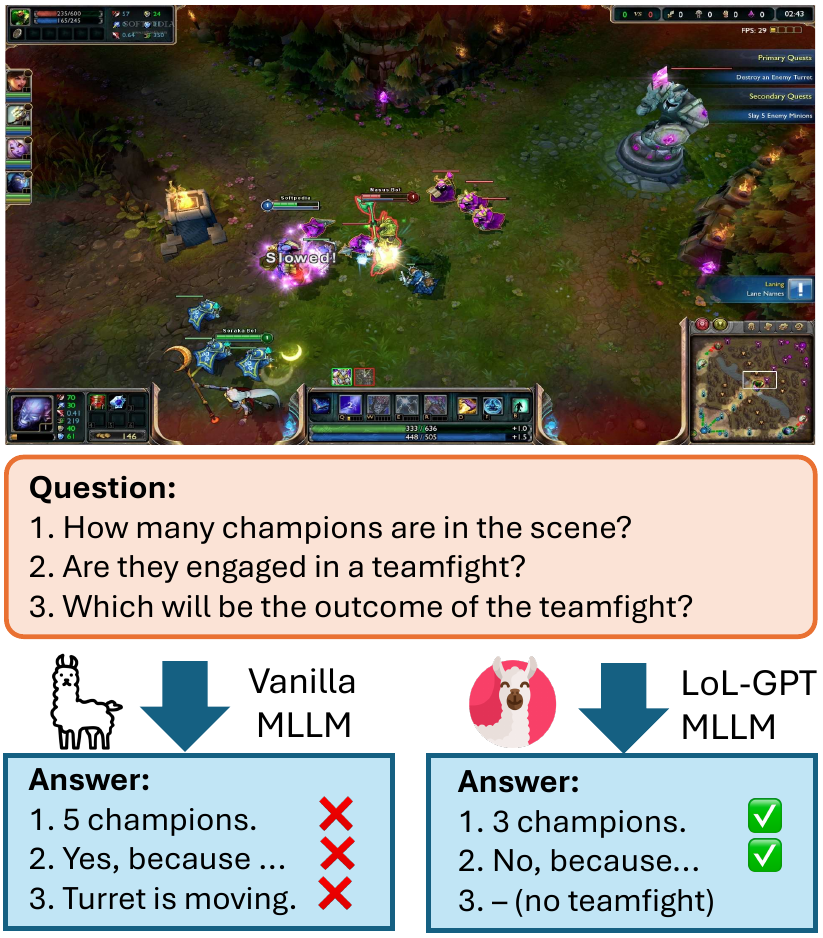}
 \caption{\textbf{Comparison of Vanilla MLLM and LoL-GPT for Teamfight Analysis.} }
 \label{fig:teaser}
\end{figure}

Despite this data availability, existing automated analysis methods remain limited in their ability to extract semantically meaningful and actionable insights. Traditional approaches typically rely on handcrafted rules, object detection, or isolated event recognition, focusing on low-level metrics such as kills, gold differences, and objectives. While useful, these approaches fail to capture higher-level strategic constructs—most notably teamfights—which are central to determining match outcomes. The intrinsic characteristics of LoL further complicate this problem. Key information is often embedded in challenging visual regions such as the minimap, which encodes player positioning, vision, and map control but is difficult for standard vision models to interpret \cite{maknee_minimap, farza2018deepleague}. Additionally, visual variability across a large roster of champions and cosmetic skins hinders robust recognition. Crucially, decisive events such as teamfights unfold over extended temporal horizons, requiring models capable of reasoning over sequences rather than individual frames. The scarcity of annotated datasets for such high-level concepts further exacerbates these challenges.

\IEEEpubidadjcol

Recent advances in Large Language Models (LLMs) and multimodal learning provide a promising direction for overcoming these limitations. Multimodal Large Language Models (MLLMs) have demonstrated strong performance in general vision–language tasks \cite{shiri2024spatial, cheng2024videollama}, yet they lack the domain-specific knowledge required to reason about complex e-sports scenarios. In particular, they struggle to capture structured gameplay concepts such as teamfights, limiting their applicability to tactical analysis.

To address this gap, we propose \textbf{LoL-GPT}, a domain-adapted multimodal framework that incrementally equips an MLLM with structured knowledge of LoL gameplay. Figure \ref{fig:teaser} illustrates the limitations of a vanilla MLLM compared to the proposed LoL-GPT framework in answering key gameplay analysis questions. The proposed approach operates in three stages. First, the model is trained to detect key in-game entities and player presence from visual inputs. Second, the notion of a teamfight is explicitly introduced through curated textual supervision, enabling semantic grounding and reliable identification of such events. Third, temporal dynamics are modeled using an LSTM module integrated within the MLLM to predict teamfight outcomes based on evolving multimodal representations.

Beyond detection and prediction, we further incorporate spatial reasoning by modeling player positions during teamfights as graphs, where nodes correspond to players and edges encode positional relationships. Spectral graph embedding techniques are applied to these representations to identify and characterize tactical formations associated with successful engagements. This combination of multimodal perception, temporal reasoning, and graph-based analysis enables the extraction of interpretable and actionable insights linking positioning strategies to competitive outcomes.

The main contributions of this work are as follows:
\begin{itemize}
\item We propose LoL-GPT, a domain-adapted MLLM framework that integrates visual, textual, and temporal learning to enable teamfight detection, understanding, and outcome prediction in LoL.
\item We introduce a multimodal pipeline that explicitly grounds high-level gameplay concepts (e.g., teamfights) within an MLLM, improving its capability for tactical reasoning in e-sports scenarios.
\item We develop a graph-based representation of player positioning and apply spectral analysis to uncover effective tactical formations associated with teamfight success.
\item We present a new annotated dataset of teamfights, including temporal segments, semantic descriptions, and outcome labels, to support training and evaluation of high-level gameplay understanding.
\end{itemize}

Overall, this work establishes a foundation for domain-aware, interpretable, and semantically rich automated analysis in competitive multiplayer online battle arena games, advancing the application of multimodal learning in e-sports analytics.





\section{Related Work}


\subsection{Sports Analysis}

There has been growing interest in the analysis of sports to improve the performance of teams and individual athletes. In many cases, game recordings followed by post-match analysis provide valuable insights into both opponents’ strategies and one’s own performance. When properly analyzed, this information can be leveraged to propose tactical, technical, and individual improvements.

Sports analysis can be conducted at multiple levels. In many sports, a common approach involves detecting objects or players along with their corresponding poses \cite{bridgeman2019multi}. This is particularly relevant in combat sports \cite{Husan-2025-bodyorientation, Lai2024FACTSFA, shariatmadar2025ai, quinn2024automation}, where body orientation and posture play a crucial role. In team sports such as soccer, these detections are often complemented by more advanced cues, including player tracking \cite{Majeed-2025-soccer, quinn2024automation}, trajectory prediction \cite{wang2025trajsv}, and temporal analysis \cite{sha2016chalkboarding}.

Beyond the analysis of in-game elements, other approaches aim to extract higher-level statistical information, such as the number of goals, match outcomes, and other performance-related metrics \cite{Rezaei-2022-soccer}. These data-driven methods provide complementary insights that support performance evaluation and strategic decision-making.

More recently, the emergence of transformer architectures and large pre-trained language models has further extended these approaches by enabling the integration of natural language into sports analytics. As a result, research efforts have increasingly shifted toward leveraging these models to enrich data-driven analysis with textual descriptions, contextual reasoning, and more interpretable insights. Recent work has also begun exploring multimodal large language models for end-to-end sports video understanding and reasoning, such as DeepSport \cite{DeepSport-2025}, which introduces an agentic reinforcement learning framework for comprehensive sports video analysis. Related efforts further investigate benchmark construction and temporal reasoning in sports videos, including SportR \cite{xia2026sportr} and tool-augmented video reasoning frameworks such as VITAL \cite{Zhang2025ThinkingWV}.

\subsection{MLLMs applied to sports}
\label{sec:mllms}

Recent advances have increasingly focused on instruction following Multimodal Large Language Models (MLLMs), which unify multimodal perception and language generation within a single autoregressive framework. Representative models such as Flamingo~\cite{alayrac2022flamingo}, BLIP 2~\cite{li2023blip2}, and PaLM E~\cite{driess2023palme} combine pretrained vision encoders with frozen or lightly adapted LLM backbones, enabling efficient multimodal reasoning while preserving strong linguistic priors. Building upon this paradigm, more recent open weight models, including LLaVA~\cite{liu2023llava}, Video LLaMA~\cite{cheng2024videollama}, and InternVL~\cite{chen2023internvl}, extend these capabilities to video understanding and spatiotemporal reasoning through the incorporation of frame level and temporal representations.

Leveraging these advancements, a growing body of work applies MLLMs to the automatic generation of sports descriptions and live commentary during gameplay~\cite{sheng2025integrating, Xiang-2025-SoccerComment, xia2024sportu, tian2025sportsgpt}. More recent approaches have further explored video-language reasoning in structured and long-horizon settings, including large-scale video MLLM benchmarks and agentic video reasoning frameworks such as Video-MME~\cite{fu2025video} and EgoSchema~\cite{mangalam2023egoschema}. These works highlight the importance of temporal grounding and multi-event reasoning in complex video understanding tasks, which directly transfers to sports analytics.

However, because each sport exhibits distinct dynamics, rules, and spatial structures, general-purpose MLLMs often require further specialization. To this end, several approaches enhance these models by integrating traditional computer vision components—such as player and ball detection or tracking modules—into the multimodal pipeline~\cite{yu2024merlin}. These hybrid systems leverage structured spatial representations to improve reasoning about player interactions and tactical formations, leading to more accurate and context-aware sports narratives.

Despite their strong performance on general-purpose benchmarks, MLLMs often struggle in specialized domains such as sports and e-sports analytics. These domains exhibit highly structured rules, dense visual scenes, domain-specific terminology, and temporally extended interactions that are underrepresented in generic pretraining corpora. Prior work has shown that vanilla MLLMs frequently rely on superficial visual cues or hallucinate incorrect explanations when applied to complex game environments~\cite{shiri2024spatial}. This limitation is particularly pronounced in Multiplayer Online Battle Arena (MOBA) games such as \textit{League of Legends}, where critical information is encoded in small-scale visual elements, implicit spatial relationships, and long-horizon tactical dependencies.



\subsection{E-sports Analysis}

Many of the techniques originally developed for the analysis of traditional sports have been successfully transferred to the e-sports domain, enabling the automatic generation of game descriptions~\cite{chen2020dota, yang2022esports, Hayakawa-2025-Valorant, zhang2024game} as well as visualizations that facilitate inspection and post-game analysis~\cite{Xenopoulos-2022-vistool}. These approaches are especially effective for e-sports that closely resemble traditional sports in terms of structure and gameplay dynamics. However, other e-sports exhibit fundamentally different mechanics, temporal dynamics, and rule systems, which limit the direct applicability of conventional sports analytics methods.

League of Legends (LoL) exemplifies this latter category, as its complex, multi-agent interactions and non-linear game dynamics necessitate specialized analysis techniques. Prior work has explored video captioning for LoL gameplay~\cite{tanaka2021lolv2t}, the modeling of player performance through game-specific metrics~\cite{zhang2024sidoperformancemodelleague, Bahrololloomi-2022-LoL}, and match outcome prediction using structured statistical features such as kill counts within logistic regression frameworks~\cite{Junior-2023-predictionlol}. While these studies provide valuable insights, they predominantly rely on either global match statistics or post-hoc analysis.

In contrast, outcome prediction from partial and localized gameplay segments—such as teamfights—remains largely unexplored, particularly in the context of multimodal reasoning. To the best of our knowledge, no existing approach leverages Multimodal Large Language Models (MLLMs) to predict match outcomes based on partial video observations of teamfights. Unlike prior outcome prediction methods that operate on aggregate match-level features, this setting requires fine-grained spatiotemporal understanding of player positioning, interactions, and tactical context. Such predictions are not merely descriptive but prescriptive, offering actionable tactical insights that can inform decision-making during gameplay and support performance improvement in future matches.

\section{Method}
\label{sec:method}

\begin{figure*}[t]
 \centering
 \includegraphics[width=\linewidth]{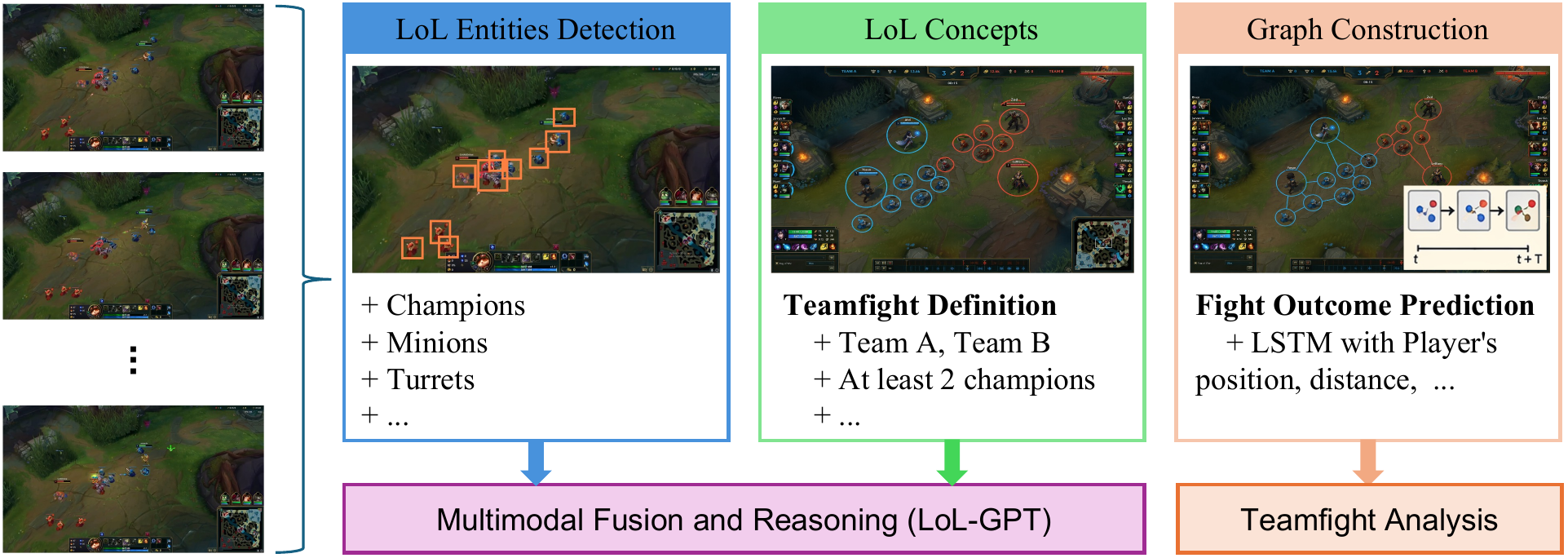}
 \caption{\textbf{LoL-GPT Framework.} Given a sequence of frames from a League of Legends match, the proposed framework first identifies key game entities and teamfight-related concepts, and subsequently performs a detailed analysis of the detected teamfight.}
 \label{fig:method_overview}
\end{figure*}

To enable tactical analysis of League of Legends (LoL) gameplay, we propose a framework that transfers LoL-specific knowledge into a Multimodal Large Language Model (MLLM), as illustrated in Figure~\ref{fig:method_overview}. First, a backbone MLLM is adapted to the LoL domain to detect in-game entities, with a particular emphasis on identifying teamfights. The detected teamfights are then analyzed using a Long Short-Term Memory (LSTM) model to predict their outcomes.

\subsection{League of Legends Game Concepts}
\label{sec:lol_intro}

\textit{League of Legends} (LoL) is a multiplayer online battle arena (MOBA) game played between two teams, $\mathcal{T}_b$ (blue) and $\mathcal{T}_r$ (red), each consisting of five players, i.e., $|\mathcal{T}_b| = |\mathcal{T}_r| = 5$. Each player $p_i \in \mathcal{T}_b \cup \mathcal{T}_r$ controls a single \emph{champion} $c_i$, and the objective of the game is to destroy the opposing team’s \emph{Nexus}. Matches are played on a fixed map with three lanes (top, mid, bottom) and surrounding jungle areas, and typically last between 25 and 45 minutes.

Gameplay consists of interactions among multiple entities, including \emph{minions} $m_j$, which spawn periodically and advance along lanes, \emph{turrets} $\tau_k$, which provide automated defense at fixed locations, and neutral objectives $o_l$ located in the jungle. The game is visualized through a fixed top-down perspective (see Fig.~1), where the main screen displays champions, structures, and combat effects within the team’s vision range. A complementary low-resolution \emph{minimap} provides a symbolic global view of the battlefield, encoding approximate champion locations, objective states, and vision information, albeit with limited spatial precision.

\vspace{3mm}

\textbf{Teamfight Definition.} A \emph{teamfight} is defined as a temporally bounded interval $[t_s, t_e]$ during which multiple champions from both teams are simultaneously engaged in combat within a localized spatial region. Let $\mathcal{C}(t) \subseteq \mathcal{T}_b \cup \mathcal{T}_r$ denote the set of champions participating in combat at time $t$. A teamfight occurs if
\begin{equation}
\label{eq:teamfight}
|\mathcal{C}(t)| \geq \theta_p \quad \forall t \in [t_s, t_e],
\end{equation}
where $\theta_p$ is a minimum participation threshold (typically $\theta_p \geq 4$), and the pairwise distances between participating champions remain below a spatial threshold $\theta_d$. Teamfights represent strategically decisive moments that often determine objective control or match momentum.

\subsection{LoL-GPT Framework}

\textbf{Input processing.} Given a gameplay video $\mathcal{V} = \{I_t\}_{t=1}^{N}$ of \textit{League of Legends}, consisting of $N$ frames, we first partition the video into a sequence of non-overlapping temporal intervals of fixed duration $s=5$ seconds. Let
\begin{equation}
\mathcal{S} = \{ S^{(q)} \}_{q=1}^{Q},
\end{equation}
where each segment $S^{(q)} = \{ I_t \}_{t=t_s^{(q)}}^{t_e^{(q)}}$ corresponds to a contiguous set of frames within one temporal interval. 

\textbf{Object detection.} For each frame of the video sequence, first we train an object detector with the main elements of the game. For each frame $I_t \in S^{(q)}$, detect a set of LoL-specific visual entities
    \begin{equation}
    \mathcal{O}_t = \{ o_{t}^{(k)} \}_{k=1}^{K_t},
    \end{equation}
where detected objects include champions $c_i$, minions $m_j$, dragons $d_i$ and neutral monsters $nm_i$.

For each temporal segment $S^{(q)}$, predict a binary label
    \begin{equation}
    z^{(q)} \in \{0,1\},
    \end{equation}
where $z^{(q)} = 1$ indicates that the interval corresponds to a teamfight, according to the definition introduced in Eq~\ref{eq:teamfight}, and $z^{(q)} = 0$ otherwise.

\textbf{Textual Augmentation.} To facilitate multimodal instruction tuning, each temporal segment is associated with a detailed textual annotation specifying whether the segment constitutes a teamfight and explaining the underlying criteria that support this classification.

To accommodate the memory limitations of the downstream Multimodal Large Language Model (MLLM), each video segment is uniformly subsampled before training. Specifically, for a segment of duration 5 seconds, we extract five representative frames, corresponding to one frame sampled at the beginning of each second. This strategy preserves the temporal evolution of the gameplay while maintaining a manageable input size for the model.

The resulting multimodal training sample consists of the five sampled frames representing the temporal segment together with its corresponding textual annotation.

\textbf{Multimodal domain adaptation via LoRA.} To enable joint reasoning over individual frames and the video interval as a whole, we adapt a general-purpose, GPT-architecture MLLM (denoted as $\mathcal{M}_0 $ to the LoL e-sports domain. To ensure parameter-efficient fine-tuning while preserving the base model's general reasoning capabilities, we apply Low-Rank Adaptation (LoRA) to obtain the domain-adapted model $\mathcal{M}$.
During training, the model is fed the subsampled images alongside the corresponding textual analyses, learning to associate temporal visual patterns with complex in-game concepts.

\textbf{LoL-GPT Inference.} The resulting model, LoL-GPT, is capable of handling complex multimodal queries regarding gameplay dynamics. Given an input video segment, users can query the model to: (1) Identify and localize specific objects and entities appearing across individual frames; (2) Evaluate whether the overall segment constitutes a teamfight; and (3) Generate natural language explanations detailing the strategic rationale behind its classification.

\subsection{Teamfight Analysis}

After identifying teamfight segments, the framework transitions from visual-semantic grounding to deep spatial-temporal tracking. We evaluate this transition through two complementary tasks: (i) teamfight outcome prediction and (ii) positional pattern analysis. In this multi-stage pipeline, the teamfight intervals localized by LoL-GPT dictate the exact temporal windows evaluated by the LSTM. The LSTM then uses the game-state positional metadata mapped during those intervals to model momentum and predict engagement success.

\textbf{Teamfight Outcome Prediction.} Due to memory constraints, LoL-GPT is limited to observing only five frames from a teamfight interval. While this restricted context is sufficient for extracting localized information, it is often inadequate for accurately predicting the final outcome of a teamfight, as important temporal dependencies may span a longer period. To overcome this limitation, teamfight outcome prediction is performed using a Long Short-Term Memory (LSTM) network. By processing the sequence of frames over time, the LSTM captures the temporal evolution of the engagement and models long-range dependencies in gameplay dynamics, enabling a more comprehensive representation of the teamfight and a more accurate estimation of its outcome.

The LSTM operates on a sequence of feature vectors encoding (i) the spatial configuration of each team’s champions and (ii) complementary team cohesion descriptors computed at each time step.

Let $\mathbf{p}i^t$ denote the position of the $i$-th champion at time $t$, and let $\mathbf{c}^t$ be the corresponding team centroid. We quantify team cohesion using two complementary measures. First, the team spread is defined as the average distance of players to the centroid:
\begin{equation}
S^t = \frac{1}{N} \sum{i=1}^{N} \left| \mathbf{p}_i^t - \mathbf{c}^t \right|_2.
\end{equation}

Second, we compute the convex hull $\mathcal{H}^t$ of the set of team member positions at time $t$, defined as the smallest convex polygon that contains all players. Formally, let $P^t = {p_1^t, \dots, p_n^t}$ denote the set of player coordinates at time $t$; then $\mathcal{H}^t = \mathrm{Conv}(P^t)$, where $\mathrm{Conv}(\cdot)$ denotes the convex hull operator computed using a standard algorithm (e.g., Graham scan or monotone chain). We then define the formation area as $\mathrm{Area}(\mathcal{H}^t)$, which captures the spatial footprint of the team formation.

Lower values of $S^t$ and $\mathrm{Area}(\mathcal{H}^t)$ indicate more compact and coordinated team formations, whereas higher values correspond to more dispersed configurations. In addition, we include the number of active players per team at each time step to account for variations in participation during the engagement.

\textbf{Graph clustering.} To further analyze teamfight dynamics, we perform graph clustering over champion spatial configurations in order to identify positional patterns associated with successful engagements.

For each time step $t$, we model each team as a fully connected spatial graph
\begin{equation}
\mathcal{G}(t) = (\mathcal{V}, \mathcal{E}(t)),
\end{equation}

where each node $v_i \in \mathcal{V}$ corresponds to a champion $c_i$, and each edge $e_{ij} \in \mathcal{E}(t)$ encodes the spatial relationship between champions $c_i$ and $c_j$, typically defined via their pairwise Euclidean distance in the game space.

Given the sequence of graphs extracted over the duration of a teamfight, we apply a spectral embedding technique to obtain a low-dimensional representation of each graph that captures the underlying structure of team formations. Specifically, for each graph $G^t = (V, E^t)$, we construct the (normalized) graph Laplacian $L^t = I - (D^t)^{-1/2} A^t (D^t)^{-1/2}$, where $A^t$ is the adjacency matrix and $D^t$ is the corresponding degree matrix. We then compute the first $d$ eigenvectors associated with the smallest non-zero eigenvalues of $L^t$, forming the spectral embedding matrix $U^t \in \mathbb{R}^{|V| \times d}$. Each graph is represented by a pooled embedding derived from $U^t$, which is subsequently clustered to identify recurring tactical configurations and positioning patterns. In our experiments, we set the number of clusters to $K=4$, corresponding to distinct formation archetypes observed in the data.

By analyzing the distribution of these clusters across winning and losing teamfights, we identify spatial arrangements that are strongly correlated with successful outcomes. This analysis provides insights into team coordination, spacing strategies, front-to-back formation structures, and other tactical behaviors that influence teamfight performance.

\subsection{Collected training data}

Due to the absence of publicly available datasets tailored to our target tasks, we collect a new dataset from YouTube gameplay videos and annotate each video manually to generate the ground truth. Since we have three different scenarios, the dataset is also divided in three different sections.

\textbf{Object detection scenario.} We sample 500 frames from a diverse set of League of Legends matches and manually annotate six semantically meaningful classes: red team champions (734 instances), blue team champions (719 instances), red team minions (1,095 instances), blue team minions (1,002 instances), dragons (10 instances), and neutral monsters (47 instances). These categories are chosen to capture the most strategically relevant in-game entities. To evaluate the YOLO architecture, we apply a 90/10 train–test split. The LoL-GPT model, in contrast, is trained using an 80/20 data split.

\textbf{Teamfight detection scenario.} We use several recordings from YouTube of approximately 6-hour gameplays. These videos are divided in segments of 5 seconds, and then 144 of these segments is annotated. Each annotation contains two types of data. The first is a binary label indicating whether the video segment contains a teamfight. The second is a textual description explaining the rationale behind the assigned label. Among the 144 annotated segments, 112 are allocated to the training set, while the remaining 32 are reserved for testing.

\textbf{Teamfight outcome prediction scenario.} We annotate 224 additional 5-second video segments, of which 78 correspond to ties, 72 to red team victories, and 74 to blue team victories. For each video segment, the position of each player is tracked where is annotated as a graph the position of the champions of each team along with other metrics such as team-level movement variance, measures of team cohesion, the number of actively engaged champions, spatial dispersion, and inter-team interaction features such as centroid distances and relative positional advantages, enabling effective modeling of temporal and strategic dynamics \cite{lipton2015critical}.








\section{Experiments}

We evaluate the proposed LoL-GPT model and compare it against three MLLM:  Llama-3.2-11B-Vision-Instruct \cite{llama3herd2024}, Qwen2.5-7B-Instruct \cite{qwen2} and InternVL \cite{chen2023internvl}. Each model is tested in two differend scenarios: (1) LoL entities detection and (2) LoL teamfight detection and definition. To the best of our knowledge, there is currently no existing method in the literature capable of performing end-to-end teamfight detection from raw gameplay video; therefore, we establish a performance benchmark by providing a comparison with this baseline vanilla MLLM. Our evaluation covers four distinct areas: First, we assess the model’s ability to detect in-game entities essential to League of Legends, such as champions, dragons, neutral monsters and minions. Second, we analyze its performance in identifying teamfights within continuous gameplay segments. Third, we evaluate its capacity to predict teamfight outcomes, categorized as a win for the blue team, a win for the red team, or a tie. Finally, we conduct a deeper analysis of player tactics using spectral graph embedding techniques to identify the specific spatial configurations and tactical formations associated with higher victory rates.

\subsection{Implementation Details}

The LoL-GPT model is based on the Llama 3.2 11B Vision-Instruct architecture and is fine-tuned using parameter-efficient fine-tuning (PEFT) with Low-Rank Adaptation (LoRA). To reduce memory requirements and improve computational efficiency, 4-bit quantization is applied via QLoRA, employing the NF4 quantization scheme with FP16 computation. All training experiments are conducted on a server equipped with four NVIDIA A10 GPUs, each with 24 GB of memory.

\textbf{Object detection.} For object detection, a YOLOv8l model \cite{jocher2023ultralytics} is fine-tuned on a custom annotated dataset comprising key in-game entities, partitioned into training and validation subsets using an 80\%/20\% split, with each image associated with corresponding YOLO-format bounding box annotations. The model is initialized with weights pretrained on the COCO dataset and subsequently optimized for 350 epochs using the AdamW optimizer with an initial learning rate of $8 \times 10^{-4}$, a batch size of 16, and an input resolution of $896 \times 896$, while data loading is performed using four worker threads. All experiments are conducted on a single GPU, with the total training time amounting to approximately 2 hours.

\begin{table}[t!]
\centering
\begin{tabular}{lcc}
\toprule
\textbf{Semantic Class} & \textbf{YOLOv8s} & \textbf{YOLOv8l} \\
\midrule
Champion (red team)   & 58\% & \textbf{76\%} \\
Champion (blue team)  & 68\% & \textbf{75\%} \\
Dragon                & 100\% & \textbf{100\%} \\
Minion (red team)     & 36\% & \textbf{41\%} \\
Minion (blue team)    & 46\% & \textbf{46\%} \\
Neutral monster       & 93\% & \textbf{93\%} \\
\bottomrule
\end{tabular}
\caption{\textbf{Object detection scenario.} Accuracy across semantic classes for YOLOv8s and YOLOv8l methods}
\label{tab:best_detection_results_yolo}
\end{table}

\textbf{Teamfight detection.} For teamfight detection, the model is trained for 10 epochs using two GPUs, with a total training time of approximately 5 hours. Training is conducted with a per-device batch size of 3 and gradient accumulation over 4 steps, resulting in an effective batch size of 12. The AdamW optimizer is employed with a learning rate of $2 \times 10^{-4}$ and a constant learning rate scheduler, while gradient checkpointing is enabled to further reduce memory consumption. The model is trained on a custom multimodal dataset composed of image–text pairs, where visual inputs are combined with structured conversational prompts. A custom data collator is implemented to process both modalities, ensuring proper alignment between image tokens and corresponding textual tokens during training.

\textbf{Teamfight outcome prediction.} For teamfight outcome prediction, we employ a temporal model based on a 4-layer bidirectional LSTM with 1024 hidden units per direction. The model processes input sequences of 32 frames (approximately 1.07 seconds at 30 FPS), enabling the capture of short-term tactical dynamics while limiting temporal dilution. A dropout rate of 0.3 is applied between LSTM layers and within the classification head to mitigate overfitting. An attention mechanism computes a context vector as a weighted sum of the LSTM outputs across all time steps. This representation is passed through two fully connected layers with batch normalization and ReLU activation, followed by a softmax layer that outputs probabilities for three classes: blue win, red win, and tie. The outcome predictor is trained using the Adam optimizer with a learning rate of $1 \times 10^{-3}$ and a weight decay of $1 \times 10^{-4}$, optimizing a categorical cross-entropy loss. Training is conducted with a batch size of 8 on two GPUs, with a total training time of approximately 5 hours.

\subsection{Results}

\subsubsection{Object Detection Scenario}

Table~\ref{tab:best_detection_results_yolo}, show the results of two trained YOLOv8 variants \cite{jocher2023ultralytics,redmon2018yolov3} on six different LoL entities. We observe that large and visually distinctive objects such as dragons and neutral monsters achieve near-perfect accuracy, while smaller and more numerous entities such as minions exhibit lower performance. This disparity highlights the challenges associated with scale variation, object density, and visual similarity in the dataset.

In Table~\ref{tab:best_detection_results}, we show the results of our LoL-GTP model compared with other three MLLM models on the same number of classes. The results indicate substantial improvements for complex classes such as champions, with gains of up to +48\%, underscoring the effectiveness of multimodal reasoning in disambiguating visually similar entities. In contrast, more limited improvements are observed for minions and neutral monsters, which can be attributed to their small size, high spatial density, and frequent occlusions, as well as the already strong baseline performance in the case of neutral monsters. The dragon class achieves almost perfect detection accuracy in all evaluated models, likely due to its rarity, large scale, and highly distinctive visual appearance, which allow it to be easily localized and distinguished from other in-game entities, particularly minions.

\begin{figure*}[t]
  \centering
  \includegraphics[width=.95\textwidth]{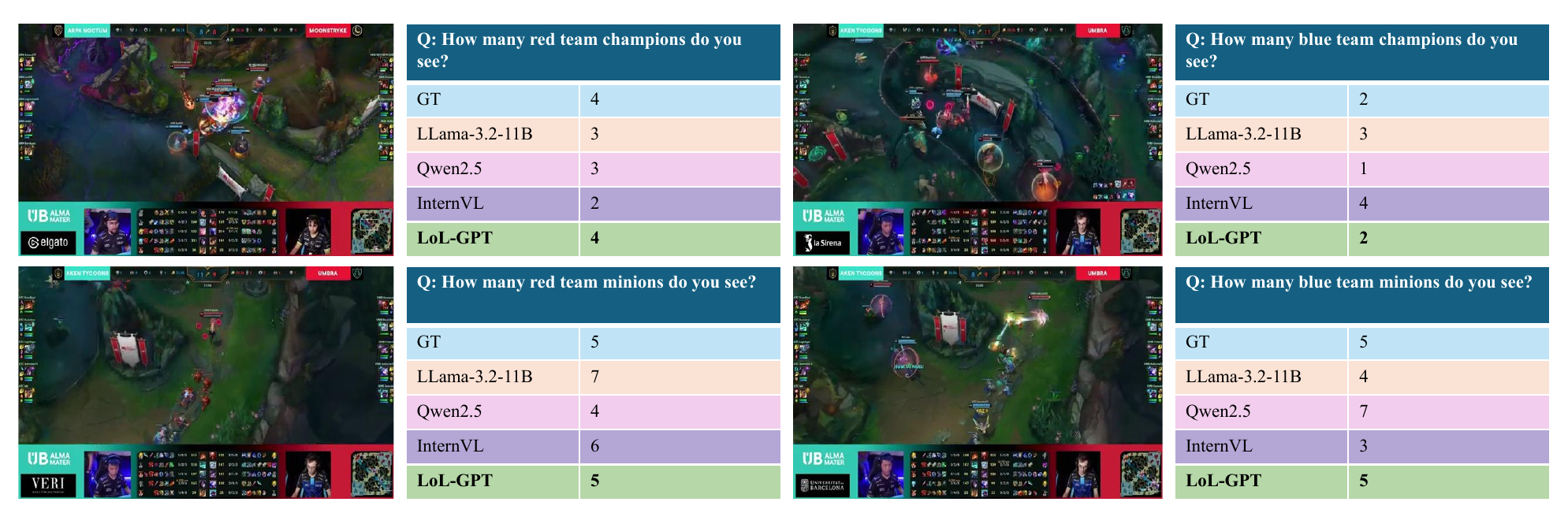}
  \caption{\textbf{Object detection scenario.} We present four examples of LoL-GPT performing entity detection within a given frame. While the vanilla model fails to identify these entities accurately, our model successfully detects them across all instances.}
  \label{fig:object_images_text}
\end{figure*}

Champions show relatively high detection accuracy compared to minions, despite their variability in appearance. This suggests that their larger size and more distinctive visual features contribute positively to detection performance. In Figure~\ref{fig:object_images_text}, we present a qualitative comparison between LoL-GPT and existing MLLMs on real gameplay images. While LoL-GPT reliably identifies and correctly counts the entities in the scene, baseline methods fail to provide accurate responses.


\begin{table}[t!]
\centering
\resizebox{\columnwidth}{!}{
\begin{tabular}{lccccc}
\toprule
\textbf{Semantic Class} & \textbf{LLaMA-3.2} & \textbf{InternVL2} & \textbf{Qwen2.5-VL} & \textbf{LoL-GPT (Ours)}  \\
\midrule
Champion (red)   & 26\%  & 15\%  & 11\%  & \textbf{61\%}  \\
Champion (blue)  & 28\%  & 25\% & 25\% & \textbf{76\%}   \\
Dragon           & 100\% & 93\% & 98\% & \textbf{100\%}   \\
Minion (red)     & 26\%  & 27\% & 27\% & \textbf{43\%}   \\
Minion (blue)    & 38\%  & 32\% & 23\% & \textbf{41\%}  \\
Neutral monster  & 90\%  & 93\% & 92\% & \textbf{93\%}  \\
\bottomrule
\end{tabular}
}
\caption{\textbf{Object detection scenario.} Accuracy across different MLLMs.}
\label{tab:best_detection_results}
\end{table}


\subsubsection{Teamfight detection scenario}

Table~\ref{tab:llm_eval} compares the performance of three multimodal foundation models—LLaMA-3.2, InternVL2, and Qwen2.5-VL—with the proposed LoL-GPT model using four standard language generation metrics: BLEU-1, BLEU-2, METEOR, and ROUGE-L. These metrics are widely used in multimodal and natural language generation tasks to evaluate how closely the generated responses match human-written references. 

Each metric captures a different aspect of language performance. BLEU-1 and BLEU-2 measure word-level and phrase-level overlap, respectively, assessing lexical accuracy and local coherence. METEOR evaluates semantic similarity by considering synonymy, stemming, and word alignment, often showing stronger agreement with human judgments. ROUGE-L measures the longest common subsequence between generated and reference texts, reflecting content preservation and sentence-level structure.

The results indicate that LoL-GPT achieves the best performance across all evaluated metrics, surpassing the baseline models by a considerable margin. This improvement highlights the importance of integrating domain-specific knowledge into MLLMs, as such knowledge enables a deeper understanding of the game's underlying mechanics and contextual interactions. Consequently, the model can generate responses that are more accurate, coherent, and aligned with expert-level game understanding.

\begin{table}[t!]
\centering
\small
\setlength{\tabcolsep}{3pt}
\renewcommand{\arraystretch}{1.0}
\resizebox{\columnwidth}{!}{%
\begin{tabular}{lcccc}
\toprule
Model & BLEU-1 & BLEU-2 & METEOR & ROUGE-L \\
\midrule
Llama-3.2-11B-Vision-Instruct & 0.1722 & 0.0714 & 0.1552 & 0.1814 \\
InternVL2-5-8B & 0.1249 & 0.0778 & 0.1166 & 0.1053 \\
Qwen2.5-VL-7B-Instruct & 0.1051 & 0.0617 & 0.0998 & 0.0923 \\
Fine-tuned (Ours) & \textbf{0.3197} & \textbf{0.1944} & \textbf{0.3053} & \textbf{0.3186} \\
\bottomrule
\end{tabular}%
}
\caption{\textbf{Teamfight detection scenario.} Performance comparison of LLaMA-3.2, InternVL2, Qwen2.5-VL, and the fine-tuned model on teamfight explanation generation tasks.}
\label{tab:llm_eval}
\end{table}

\begin{figure}[t]
  \centering
  \includegraphics[width=.49\textwidth]{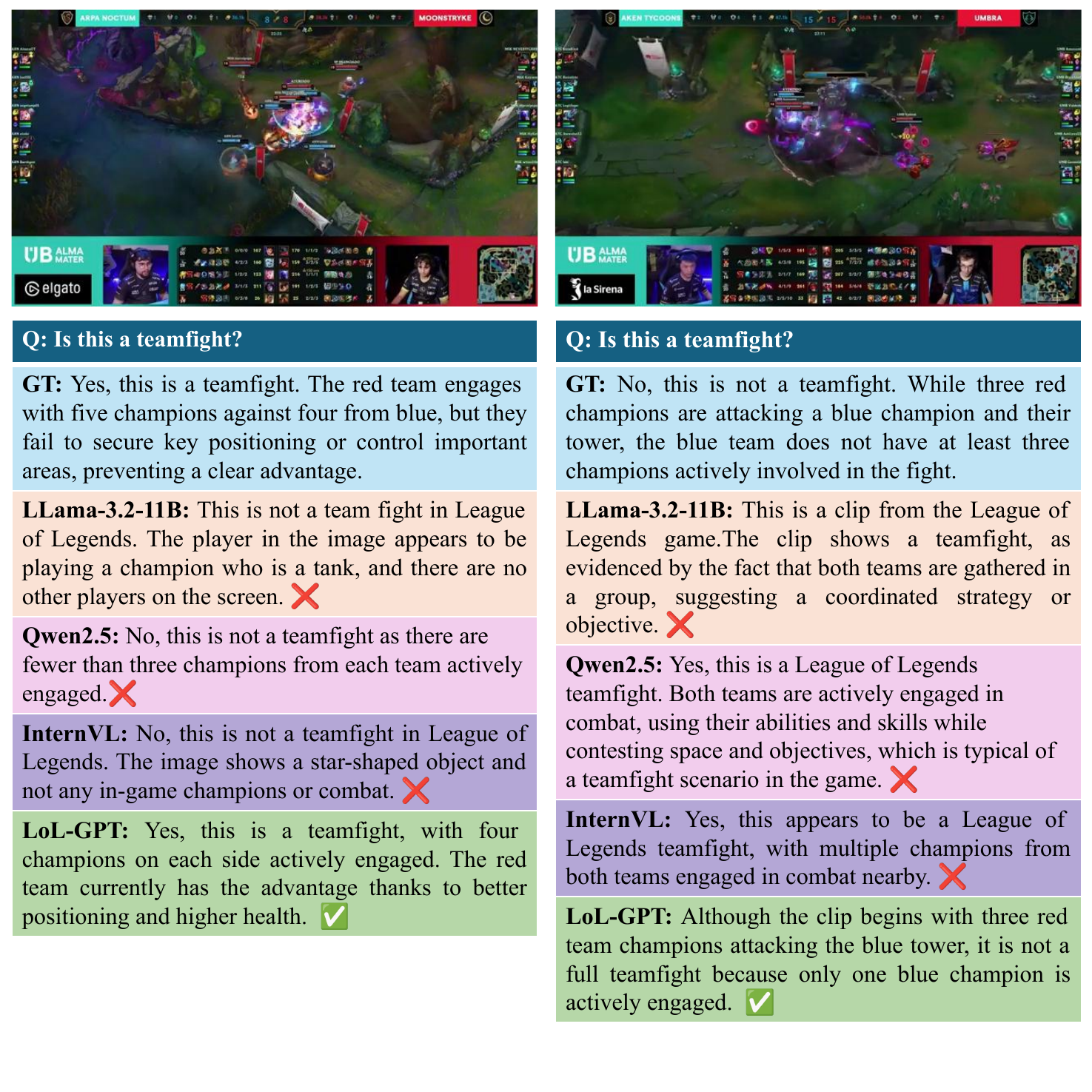}
  \caption{\textbf{Teamfight detection scenario.} Qualitative comparison of teamfight detection and explanation in League of Legends. When presented with the same gameplay frame and user query, our fine-tuned model accurately identifies the teamfight and provides a context-aware explanation. In contrast, the base model fails to classify the scene correctly and offers an irrelevant explanation. This comparison highlights how domain-specific fine-tuning enhances both perceptual accuracy and logical reasoning.}
  \label{fig:teamfight_images_text}
\end{figure}

To further highlight the differences between the evaluated methods, we provide a qualitative analysis in Figure~\ref{fig:teamfight_images_text}. This figure presents the input query, the ground-truth description used during LoL-GPT training, and the responses generated by each model. As can be observed, LoL-GPT not only correctly identifies the occurrence of a teamfight but also captures important tactical details, including champion engagement patterns, player positioning, and relative health conditions. These observations demonstrate the model's enhanced ability to reason about complex in-game situations and generate detailed, contextually accurate descriptions. In contrast, the baseline models often fail to recognize key events or provide incomplete and generic explanations, reflecting their limited understanding of the game's dynamics and lack of domain-specific contextual knowledge.

Additional qualitative analysis reveals that the fine-tuned model is more robust when answering follow-up questions focused on tactical assessment rather than numerical scores. For example, when prompted with ``Who is winning and why? Don't make attention to the score,'' our LoL-GPT model correctly emphasizes positioning, engagement status, and relative health of champions, whereas other baseline models frequently defaults to referring to scoreboard information or misidentifying the engagement. 

\begin{table}[h]
\centering
\begin{tabular}{lccc}
\toprule
\textbf{Metric (\%)} & \textbf{U-LSTM} & \textbf{T-LSTM} & \textbf{Improvement} \\
\midrule
Accuracy      & 63.6 & 73.3 & +9.7 \\
Precision     & 17.5 & 24.1 & +6.6 \\
Recall        & 40.0 & 38.0 & -2.0 \\
Specificity   & 67.7 & 79.4 & +11.7 \\
F1-score      & 24.4 & 29.5 & +5.1 \\
\bottomrule
\end{tabular}
\caption{\textbf{Outcome prediction scenario.} Performance comparison between untrained LSTM (U-LSTM) and trained LSTM (T-LSTM) for teamfight outcome prediction, including absolute improvements in percentage points.}
\label{tab:model_comparison}
\end{table}

Beyond single-frame evaluations, the fine-tuned model also demonstrates improved temporal consistency across sequential frames within a teamfight, generating coherent narratives that describe the evolution of engagements over time. This aspect is particularly important for downstream applications such as automated commentary generation and strategy analysis, where accurate and temporally consistent understanding of teamfights is critical.

\begin{figure}[t]
    \centering
    \includegraphics[width=\columnwidth]{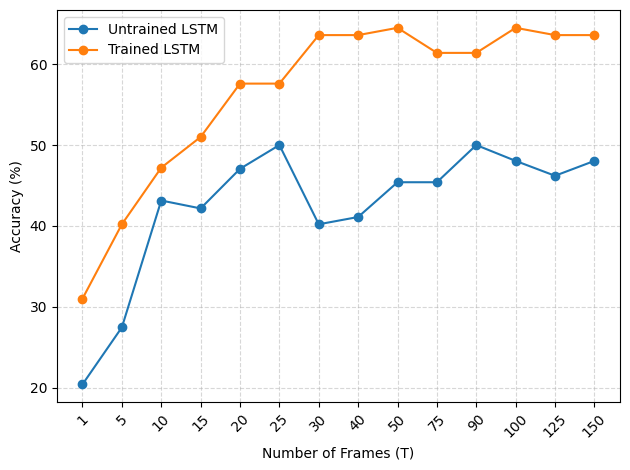}
    \caption{\textbf{Outcome prediction scenario.} Classification accuracy as a function of the number of input frames used for prediction. Results are shown for both the proposed model and a baseline approach. Each model performs inference using only the first $N$ frames of each video, illustrating how classification performance changes as more temporal information becomes available.}
    \label{fig:accuracy_vs_frames}
\end{figure}

\subsubsection{Outcome prediction scenario}

We present the results for teamfight outcome prediction in Table~\ref{tab:model_comparison}. We compare an out-of-the-box LSTM model (U-LSTM) with a trained LSTM model fine-tuned on game data (T-LSTM), evaluating both using accuracy, precision, recall, specificity, and F1-score. Overall, T-LSTM consistently outperforms U-LSTM across most metrics, achieving a substantial improvement in accuracy from 63.6\% to 73.3\% (+9.7 points). Precision also increases from 17.5\% to 24.1\% (+6.6 points), indicating a reduction in false positives and improved reliability of positive predictions. This is reflected in the higher F1-score, which rises from 24.4\% to 29.5\% (+5.1 points), showing a better balance between precision and recall.

Despite these gains, recall slightly decreases, suggesting a modest reduction in sensitivity. Overall, while the trained model is more conservative and better at avoiding false positives, it still struggles to reliably identify the correct teamfight outcome. The relatively low F1-score indicates that distinguishing between blue team wins, red team wins, and ties from short 5-second teamfight segments remains a challenging task, likely due to limited temporal information in the input representation.

\begin{figure}
\includegraphics[width=\linewidth]{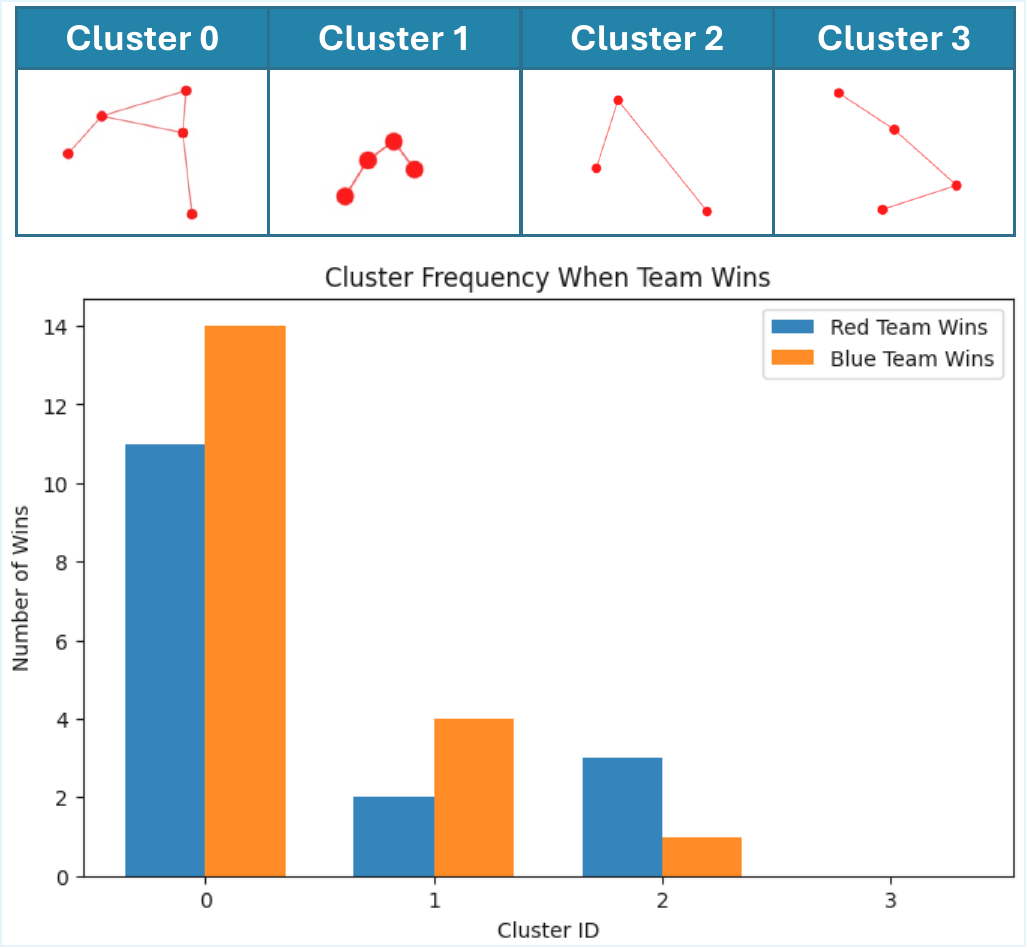}
\caption{\textbf{Positional analysis.} The top row shows the mean cluster graph configuration, while the bottom row shows the number of frames in which each team’s champions are assigned to each of the four clusters.}
\label{fig:team_clusters}
\end{figure}

To further analyze these results, we illustrate the evolution of prediction accuracy over time for both the trained and untrained LSTM models in Figure \ref{fig:accuracy_vs_frames}. Two key trends can be observed. First, prediction accuracy increases as the teamfight progresses temporally. This behavior is expected, since later frames provide richer contextual information from the gameplay, enabling more reliable predictions. Second, the trained LSTM consistently outperforms the vanilla (untrained) model across all time steps. This improvement is also expected, as the trained model benefits from learned domain-specific representations of League of Legends dynamics, whereas the vanilla model lacks contextual understanding of game mechanics and therefore produces less informed predictions.


\subsection{Tactical Analysis}

Once we have trained a model capable of detecting and predicting teamfight outcomes, we perform a more in-depth analysis to leverage these capabilities for identifying optimal tactics and player positioning that maximize the probability of winning a teamfight. In this case, shown in Figure \ref{fig:team_clusters}, we apply spectral graph theory to the positions of each team’s champions and perform clustering analysis on the resulting graphs over time. This allows us to identify the most predominant spatial configurations during teamfights. In the top row of the Figure \ref{fig:team_clusters}, we present the mean clusters obtained through spectral graph theory. The accompanying bar chart shows the number of teamfights won by each team for each positional configuration of the champions. We find that the clusters associated with higher success rates tend to exhibit champions positioned closer together, as well as a higher number of champions involved in the engagement, which is consistent with intuitive gameplay dynamics.

\section{Conclusions}

We introduced \textbf{LoL-GPT}, a novel knowledge-driven multimodal framework designed to extract high-level strategic intelligence from League of Legends teamfights. By systematically integrating domain-specific concepts into a foundational Multimodal Large Language Model (MLLM), we bridge the gap between raw visual data and nuanced tactical reasoning. Our framework demonstrates superior performance across two key tasks: (1) high-fidelity detection of in-game entities, (2) semantic identification of teamfight engagements within continuous gameplay. The trained model was then employed for a comprehensive analysis of teamfights, exploring the relationship between teamfight outcome prediction and the spatial positioning of each team's champions, thereby providing a more informative characterization of gameplay.

Although the proposed model establishes a solid foundation for automated e-sports analytics, several limitations remain to be addressed in future work. In particular, we intend to integrate teamfight analysis directly into the model and broaden the tactical analysis currently based on champion positioning to include additional in-game entities. Furthermore, future developments will incorporate complementary sources of information generated during matches, such as commentator transcripts and minimap data, with the goal of enhancing the model’s analytical depth and overall performance. In addition, future work will focus on improving teamfight outcome prediction, as accurately distinguishing between blue team wins, red team wins, and ties from short 5-second segments remains a challenging problem that requires richer temporal and contextual information.




\bibliographystyle{IEEEtran}
\bibliography{references}






\end{document}